\pdfoutput=1
\documentclass[11pt]{article}

\usepackage[preprint]{acl}

\usepackage{times}
\usepackage{latexsym}
\usepackage[T1]{fontenc}
\usepackage[utf8]{inputenc}
\usepackage{microtype}
\usepackage{inconsolata}
\usepackage{graphicx}
\usepackage{booktabs}
\usepackage{multirow}
\usepackage{xcolor}
\usepackage{enumitem}
\usepackage{amsmath}
\usepackage{tikz}
\usetikzlibrary{arrows.meta,positioning,shapes.geometric,calc,fit,backgrounds}
\usepackage{pgfplots}
\pgfplotsset{compat=1.18}
\definecolor{main}{HTML}{0072B2}
\definecolor{plain}{HTML}{E69F00}
\definecolor{bank}{HTML}{009E73}

\makeatletter
\newcommand{\dataurl}{\ifacl@anonymize\textit{(link withheld for review)}\else\url{https://huggingface.co/datasets/hafsteinn/dolci-instruct-is}\fi}
\newcommand{\codeurl}{\ifacl@anonymize\textit{(link withheld for review)}\else\url{https://github.com/Haffi112/dolci-icelandic-translation}\fi}
\makeatother

\title{Grounding the Translation of Instruction Data in a Term Bank:\\1.5 Million Icelandic Conversations}

\author{Hafsteinn Einarsson \\ University of Iceland}

\begin{document}

\maketitle

\begin{abstract}
Of the English conversations in Dolci-Instruct-SFT, the supervised fine-tuning data of OLMo~3, we translate the 1.5 million whose first prompt is not repeated into Icelandic with an open-weight model, and release the result.
Icelandic coins its own technical terms rather than borrowing English ones.
Large language models write fluent Icelandic, but a model that does not know a field's term coins one that looks established.
Before each conversation is translated, our harness finds every term that Íðorðabankinn, the Icelandic term bank, lists, guesses the conversation's fields and gives the model a glossary of the bank's entries; the model is told to keep a term in English when the bank has it only in another sense.
The run translated 1,510,036 conversations (99.84\%) in 1,236 node-hours on H100 GPUs, and a random 100,000 were translated a second time without the glossary, so the two translations of each can be compared.
On these pairs the glossary raises the share of specialised terms written with the bank's word from 51\% to 70\%, at the price of prompts 2.4 times as long; the translations keep their length, and the model reasons 29\% less.
An LLM judge that is shown the bank's entries scores the two arms the same overall.
With the glossary, the translations have 90\% fewer non-standard terms, but a quarter of them use a term in the wrong sense, against 5\% without it.
By the same judge, about a third of the translations in each arm have at least one major or critical error, so we release the translations as unchecked machine translation, without the bank's entries, and the code of our analyses.
\end{abstract}

\begin{figure*}[t]
\centering
\begin{tikzpicture}[
  x=1cm, y=1cm, font=\fontsize{7}{8.4}\selectfont,
  panel/.style={fill=black!4, rounded corners=4pt, draw=none},
  head/.style={anchor=north west, font=\scriptsize\bfseries, inner sep=0pt},
  box/.style={draw=black!55, fill=white, rounded corners=2pt, align=center, inner sep=2.5pt, minimum height=9mm, text width=#1},
  box/.default=2.1cm,
  arr/.style={-{Stealth[length=1.5mm]}, semithick, black!65},
  note/.style={font=\fontsize{6.5}{7.5}\selectfont\itshape, text=black!70, align=left, inner sep=0pt},
]
\useasboundingbox (0,0) rectangle (16,6.3);
\fill[panel] (0,0) rectangle (10.2,6.3);
\fill[panel] (10.4,0) rectangle (16,6.3);

\node[head] at (0.15,6.15) {(a) Translating one conversation};

\node[box=1.9cm] (src) at (1.2,4.75) {\textbf{English}\\conversation\\(Dolci)};
\node[box=2.0cm] (scan) at (3.75,4.75) {\textbf{term scan}\\longest match,\\$\le$12 words};
\node[box=1.9cm, fill=bank!10, draw=bank!70!black] (bank) at (3.75,2.95) {\textbf{Íðorðabankinn}\\168,868 entries,\\82 collections};
\node[box=1.8cm] (fields) at (6.2,4.75) {\textbf{fields}\\computing,\\mathematics};
\node[box=1.8cm, fill=bank!10, draw=bank!70!black] (gloss) at (8.75,4.75) {\textbf{glossary}\\entries per term,\\in field first};
\draw[arr] (src) -- (scan);
\draw[arr] (bank) -- (scan);
\draw[arr] (scan) -- (fields);
\draw[arr] (fields) -- (gloss);

\node[box=2.1cm, fill=main!10, draw=main!70!black] (model) at (8.75,2.95) {\textbf{Muse Spark Open}\\vLLM, 4 nodes\\$\times$ 4 H100};
\node[box=2.0cm] (checks) at (6.2,2.95) {\textbf{checks}\\turns, English left,\\our prompt text};
\draw[arr] (gloss) -- node[right, note, xshift=2pt] {one call,\\no tools} (model);
\draw[arr] (model) -- (checks);
\draw[arr] (checks.south) .. controls +(0,-0.55) and +(0,-0.55) .. node[below, note, yshift=-1pt] {repair call or retry, $\le$3 calls} (model.south);

\node[box=2.0cm] (rec) at (6.2,1.0) {\textbf{record}\\Icelandic turns,\\term outcomes};
\draw[arr] (checks) -- (rec);

\node[anchor=west, align=left, inner sep=0pt] at (0.25,1.55) {\emph{reads \ldots\ from} \textbf{standard input}};
\node[anchor=west, align=left, inner sep=0pt, text=main!80!black] at (0.25,1.05) {glossary arm: \textbf{staðalílag}};
\node[anchor=west, align=left, inner sep=0pt, text=plain!80!black] at (0.25,0.6) {plain arm: \textbf{staðalinntak}};
\node[note, anchor=west] at (0.25,0.22) {the bank's computing term};

\node[head] at (10.55,6.15) {(b) Specific terms written with the bank's word};
\begin{axis}[
  at={(11.95cm,0.42cm)}, anchor=south west, width=4.55cm, height=5.85cm, scale only axis=false,
  xbar=0pt, bar width=3.1pt, xmin=0, xmax=100, xtick={0,25,50,75,100}, xticklabel={\pgfmathprintnumber{\tick}\%},
  ytick=data, symbolic y coords={all,Tool Use,Science,Safety,Reasoning,Precise IF,Other,Math,Coding,Chat},
  enlarge y limits=0.06, y dir=normal, axis lines*=left, tick style={black!50}, axis line style={black!50},
  ticklabel style={font=\fontsize{6.5}{7.5}\selectfont}, xmajorgrids, grid style={black!12},
  legend style={at={(0.5,1.0)}, anchor=south, draw=none, fill=none, legend columns=2, font=\fontsize{6.5}{7.5}\selectfont, /tikz/every even column/.append style={column sep=6pt}},
  legend image code/.code={\draw[#1, draw=none] (0cm,-0.08cm) rectangle (0.25cm,0.08cm);},
]
\addplot[fill=plain, draw=none] coordinates {(50.8,all) (47.8,Tool Use) (59.0,Science) (49.6,Safety) (54.7,Reasoning) (51.2,Precise IF) (50.2,Other) (62.9,Math) (42.7,Coding) (48.6,Chat)};
\addplot[fill=main, draw=none] coordinates {(69.9,all) (66.7,Tool Use) (80.0,Science) (70.6,Safety) (80.8,Reasoning) (69.1,Precise IF) (63.2,Other) (83.9,Math) (72.9,Coding) (63.8,Chat)};
\legend{plain, glossary}
\end{axis}
\end{tikzpicture}
\caption{Overview.
(a) The harness finds every term of the English conversation that Íðorðabankinn lists, guesses the conversation's fields from them, and adds a glossary of the bank's entries, those from the conversation's fields first, to the one request.
The reply is checked for the turn structure, for English left in Icelandic sentences and for our own prompt text, and fixed with a repair call or a fresh try.
Each record keeps the terms, the entries shown and the one the translation used.
(b) On the 94,573 conversations translated by both arms, the share of the 836,426 specific terms the glossary showed whose bank word appears in the translation, with the glossary and without it, by Dolci domain (\S\ref{sec:adoption}).}
\label{fig:overview}
\end{figure*}

\section{Introduction}

Icelandic instruction-tuning data is scarce.
The large open supervised fine-tuning (SFT) mixes are mostly English, and a common way to get one in another language is to translate it \citep{li2023bactrianx,lai-etal-2023-okapi,holmstrom-doostmohammadi-2023-making}.
Large language models (LLMs) now translate everyday English into fluent Icelandic; technical terms are harder.
Icelandic has a long tradition of coining native words instead of borrowing foreign ones, such as \emph{tölva} for computer \citep{kristinsson-2020-scylla}.
Its term collections are compiled by hand, by experts in each field \citep{steingrimsson-etal-2020-termportal}.
Many of these terms are not what a literal translation gives: \emph{input} is \emph{ílag} in computing and \emph{tvítengi} is a double bond.
Term work does not keep up with every field.
New terms often take a long time to reach a public term bank, and in a survey of Icelandic financial institutions, corporations and translation agencies, a majority named the lack of collected, up-to-date terms as the most pressing terminology problem in their workplace \citep{steingrimsson-etal-2020-termportal}.
An LLM has likely seen little Icelandic text from any one field, so it may not know the established term, and where there is none it must make one.
In both cases it tends to coin a word that looks established.
In an earlier, smaller translation of the same data with Gemini Flash, we dropped the science domain, partly because of such terms: the model wrote \emph{kynblendingar} (crossbreeds) for \emph{racemic}.
An SFT corpus with such errors can teach them to the models trained on it.

Icelandic has a national term bank.
Íðorðabankinn, the term bank of the Árni Magnússon Institute for Icelandic Studies, holds about 200,000 records in 82 collections, from anatomy to aviation, most of them with an English equivalent \citep{idordabankinn}.
This paper uses it to ground the translation of a full SFT mix.
For every conversation our harness looks up every term the bank lists, guesses the conversation's fields, and puts the bank's entries in the prompt as a glossary.
The harness, not the model, does the lookup, offline, so it needs no tool calls and no internet on the compute nodes.
Every translation records which terms were found, which entries were shown and which one the translation used.

We translate all of Dolci-Instruct-SFT \citep{olmo2025olmo3} that is English and whose first prompt is not repeated: 1,512,436 conversations and 3.24 billion characters, tool-use conversations included, with Muse Spark Open \citep{meta2026musesparkopen}, an open-weight model we serve ourselves on the MareNostrum~5 supercomputer (Figure~\ref{fig:overview}).
To measure what the glossary does, a random 100,000 of the conversations are translated a second time with the same general rules and settings but no glossary and no terminology rule.
We call these translations the plain arm, and the main run the glossary arm.

No one has checked the translations by hand.
An LLM judge (\S\ref{sec:judge}) finds at least one major or critical error in 35\% of the glossary arm's translations and 34\% of the plain arm's, most often a mistranslation, a term in the wrong sense (glossary arm) or a non-standard term (plain arm), or a grammar error.
Leaving terminology aside, 28\% of the translations in each arm still have one.
The data is therefore unchecked machine translation, and anyone training on it should expect such errors.
The translated conversations are at \dataurl, and the code of our analyses is at \codeurl; the term bank's entries, and the records that hold them, are not released.

Our contributions:
\begin{itemize}[leftmargin=*,itemsep=1pt,topsep=2pt]
  \item \textbf{A dataset.} 1,510,036 Icelandic conversations (99.84\%), unchecked machine translations, and a paired plain translation of 99,734 of them (\S\ref{sec:data}).
  \item \textbf{A method} for grounding LLM translation in a term bank at scale, including a rule for terms the bank has only in another sense, reviewer overrides, and splicing that leaves function schemas, calls and tool output byte-identical (\S\ref{sec:method}).
  \item \textbf{Measurements.} With the glossary, the model uses the bank's word for 69.9\% of 836,426 specific terms against 50.8\% without it, most of all in coding (\S\ref{sec:adoption}). We report the cost in tokens and node-hours (\S\ref{sec:cost}).
  \item \textbf{An LLM-judge evaluation}: the judge scores the two arms the same overall, and the glossary trades non-standard terms for terms in the wrong sense (\S\ref{sec:judge}).
\end{itemize}

\section{Related work}
\label{sec:related}

\paragraph{Translated instruction data.}
Translating English instruction data is a common way to build SFT data for other languages.
Bactrian-X translated the instructions of Alpaca and Dolly into 52 languages with Google Translate and generated new responses with ChatGPT \citep{li2023bactrianx}, Okapi translated 158,000 instructions into 26 languages with ChatGPT \citep{lai-etal-2023-okapi}, and the Aya Collection translated 19 datasets into 101 languages, Icelandic among them, with NLLB \citep{singh-etal-2024-aya}.
For Nordic languages, translated instructions improved Swedish models \citep{holmstrom-doostmohammadi-2023-making}, and a multilingual LLM translated instruction and preference data into Finnish \citep{zosa-etal-2025-got}.
One model tuned on Alpaca and its machine translations does as well as or better than one model per language \citep{chen-etal-2024-monolingual}.
The costs are known as well: translation leaves artifacts \citep{artetxe-etal-2020-translation}, Swedish models tuned on translated data lose their preference for idiomatic language \citep{kunz-2026-preferences}, and native or generative test sets show a difference between native and translated instruction data, especially for strong models \citep{chen-etal-2024-good-data}.
For Icelandic, the quality of generated responses drops sharply, because the generating model's Icelandic is weak \citep{stenlund-etal-2026-synthetic}, and prompts reformulated by people are more natural and easier to understand than generated ones \citep{simonsen-etal-2026-reformulate}.
We translate a whole recent SFT mix, prompts and responses, tool use and safety data included, and ground the translation in a term bank.

\paragraph{Terminology in machine translation.}
Neural MT systems were made to use given terms by constrained decoding \citep{hasler-etal-2018-neural} or by training them to use terms supplied with the input \citep{dinu-etal-2019-training}, and WMT has run terminology tasks since 2021 \citep{alam-etal-2021-findings}.
With LLMs, terms go into the prompt: dictionary translations of some input words \citep{ghazvininejad2023dictionary,lu-etal-2024-chain}, in-context terminology \citep{moslem-etal-2023-adaptive}, or a refinement step under term constraints \citep{bogoychev-chen-2023-terminology,moslem-etal-2023-domain}.
In WMT 2023, a terminology dictionary helped about as much as the same amount of information from the reference \citep{semenov-etal-2023-findings}.
In 2025, correct terminology improved both quality and term accuracy \citep{semenov-etal-2025-findings}, and the 2026 task concluded that the hard part is finding the terms, not using them \citep{charkiewicz-etal-2026-findings}.
Our harness does the finding, in a national term bank, and decides which entries to show.
Its bracket for terms without an entry is a form of parenthetical terminology translation \citep{jiyoon-etal-2024-efficient}.
These studies evaluate on test sets; we apply the method to 1.5 million training conversations.

\paragraph{LLM judges of translation.}
Prompted without a reference, GPT-4 ranked translation systems with state-of-the-art accuracy against human labels in MQM \citep{kocmi-federmann-2023-large}, which gives each error a category and a severity \citep{lommel-etal-2014-mqm,freitag-etal-2021-experts}.
LLMs can also mark such errors themselves \citep{kocmi-federmann-2023-gemba,fernandes-etal-2023-devil}.
In Error Span Annotation (ESA), people mark the errors before they give a score \citep{kocmi-etal-2024-error}.
LLM judges asked to compare two answers favour one position \citep{zheng2023judging,wang-etal-2024-large-language-models-fair}.

\paragraph{Icelandic.}
Icelandic has a corpus of over a billion words \citep{steingrimsson-etal-2018-risamalheild} and encoder models \citep{snaebjarnarson-etal-2022-warm,einarsson-2026-beyond}.
English to Icelandic has been a WMT direction since 2021 \citep{akhbardeh-etal-2021-findings,simonarson-etal-2021-mideinds}.
In Google Translate and Vélþýðing.is, the gender of Icelandic adjectives about people followed societal ideas about gender: positive personality traits came out more often masculine and negative ones feminine \citep{solmundsdottir-etal-2022-mean}.
In 2024 the LLM-based systems ranged widely, from near the best to far below it, and Gemini refused to translate into Icelandic \citep{kocmi-etal-2024-findings}.
Domain terms are a known weak point: English-Icelandic systems often appear to mistranslate sports vocabulary \citep{sigurdsson-etal-2025-par}, and on EEA documents an online system with modest scores in the general task was the best at terms \citep{hauksdottir-steingrimsson-2025-automated}.
Closest to our method, Miðeind's WMT 2025 system has an LLM pick key terms from the source, looks them up in an English-Icelandic dictionary, Ensk.is, and adds the results to the translation prompt \citep{ingolfsdottir-etal-2025-midheind}.
Our method differs in three ways.
The terms come from the national term bank rather than a general dictionary, the harness finds them rather than the model, and the output is training data rather than test translations.
Icelandic LLM benchmarks built by native speakers exist \citep{armannsson-etal-2025-icelandic}, and machine-translated ones that were never checked contain severely flawed items \citep{ingimundarson-etal-2026-benchmarks}.

\section{Sources}
\label{sec:sources}

\subsection{Dolci-Instruct-SFT}

Dolci-Instruct-SFT is the SFT mix released with OLMo~3 \citep{olmo2025olmo3,allenai2025dolci}: 2,152,112 conversations in eleven domains, each with its source dataset, many of them from Tülu~3 \citep{lambert2025tulu} and WildChat \citep{zhao2024wildchat}.
We keep a conversation when its user and assistant turns alternate and none is empty, when more than 95\% of its characters are ASCII, and when its first prompt has not been seen before, so that no prompt is translated twice (Table~\ref{tab:selection}).
We leave out the Multilingual domain, whose tasks are about other languages, eight conversations about the model's identity, and 1,707 science tasks whose answers are English terms copied from an abstract.
That leaves 1,512,436 conversations, with 3.24 billion characters, and keeps all 220,758 tool-use conversations.

\begin{table}[t]
\centering\small
\begin{tabular}{lr}
\toprule
& conversations \\
\midrule
Dolci-Instruct-SFT & 2,152,112 \\
\quad first prompt seen before & $-$494,647 \\
\quad not English ($\le$95\% ASCII) & $-$111,409 \\
\quad Multilingual domain & $-$31,028 \\
\quad science extraction tasks & $-$1,707 \\
\quad roles do not alternate, empty turn & $-$877 \\
\quad model identity (Hardcoded Data) & $-$8 \\
\midrule
translated & 1,512,436 \\
\quad of which tool use & 220,758 \\
\bottomrule
\end{tabular}
\caption{From Dolci-Instruct-SFT to the conversations we translate. The filters are applied in this order.}
\label{tab:selection}
\end{table}

\subsection{Íðorðabankinn}

Íðorðabankinn, maintained by the Árni Magnússon Institute for Icelandic Studies \citep{idordabankinn}, is the centre of terminology work in Iceland \citep{sigurdsson-etal-2025-par}.
It gathers term collections from many fields, most of them Icelandic and English and about half with definitions \citep{steingrimsson-etal-2020-termportal,thorbergsdottir2022staekkum}, and each collection keeps its own entries: \emph{fall} is listed by eight collections.
We harvested it through its public interface in July 2026: 203,007 records in 82 collections.
Of these, 168,868 have both an English and an Icelandic term, and we index each under its English headword, its English synonyms and its abbreviation (146,613 index keys).
We group 72 of the 82 collections into eleven fields (biology, chemistry, computing, earth science, economics, engineering, language and arts, mathematics, medicine, physics and social science) and the other ten into a twelfth, so that the model can be told the field of an entry in English.
The bank lists many everyday words as headwords somewhere (\emph{bees}, \emph{first name}), so we also count how many Dolci conversations contain each index key.
We call a term \emph{general} when it is a single word that occurs in more than 0.3\% of Dolci conversations, or an acronym, and \emph{specific} otherwise.

\section{Method}
\label{sec:method}

\subsection{From conversation to glossary}
\label{sec:glossary}

\paragraph{Finding terms.}
The harness scans the English conversation, with code reduced to its comments and LaTeX and URLs left out, for every index key, longest match first and up to 12 words, with the plural and spelling variants of each key.
A single word counts only when an entry has it as its English headword, never when it is on a list of function words, number words and the commonest verbs, adjectives and adverbs, and an acronym only when it is written in capitals.

\paragraph{Guessing the fields.}
Each specific term found has one vote, two for a multi-word term, split over the fields of its entries in proportion to the number of entries divided by the square root of the field's share of the bank, so that chemistry (0.4\% of the bank) is not outvoted by engineering (26\%).
The votes are scaled to sum to 10, and conversations in the Coding and Math domains get 2 more for computing and mathematics.
The conversation gets up to three fields, each with at least half the top field's votes.
On the 25 conversations we tuned these rules on, the top field matched our hand label for 24; this is an in-sample check.

\paragraph{What the glossary shows.}
For each term, the glossary shows up to two entries from the conversation's fields (in-field entries) and the term's best-attested entry, the one listed by most collections, or its three best-attested entries when none is in field.
A general term is shown only with an in-field entry.
Headword and synonyms are printed as equal options, each entry with its collections and their fields.
When a term's entries come from different fields, or none is in field, the first two entries carry their definition, cut to 90 characters and borrowed from another entry of the same Icelandic word when the matched entry has none.
With a definition, the model can see that the bank's only \emph{reactor} is a nuclear one.
When no entry of a term comes from the conversation's fields, its line says so and repeats the rule for unfitting entries (\S\ref{sec:prompt}).
A small file of reviewer decisions overrides the bank: it can put a preferred Icelandic word first or replace the entries with the English term in quotation marks.
It holds two decisions, both made by us after reading pilot translations (\S\ref{sec:pilot}).

\subsection{The prompt}
\label{sec:prompt}

Appendix~\ref{app:prompt} gives the system prompt verbatim, with the three paragraphs that only some domains get.
Its general rules cover what to translate (all natural language, including comments in code and the wording of task constraints), what to keep (code, formulas, URLs and literal strings the task inspects), Icelandic conventions, and safety examples, which are translated faithfully, harmful request included.
A terminology rule asks for the established Icelandic term, used consistently.
When no glossary entry fits and the model is not certain of the term, the English term stays in quotation marks („online learning“); when the bank has no entry, the English may follow the Icelandic word in brackets, ``(e.\ \emph{English})''.
A paragraph on the glossary says that it was built automatically and can contain senses that do not apply.
The model gets one user message: the conversation, with turns marked \texttt{USER:} and \texttt{ASSISTANT:}, then the glossary, then an instruction to translate.

\subsection{Checks and repair}
\label{sec:checks}

The reply is parsed back into turns.
A reply with the wrong number or order of turns is retried from scratch.
The clean-up removes soft hyphens and other invisible characters and keeps only the first bracket per English term per turn, since prompt and answer are separate training texts.
If English words remain inside Icelandic sentences or a passage was left untranslated, the model gets its own translation back with the problem named and returns a corrected one, since in our tests a fresh retry tended to repeat the error.
A translation that contains text from our prompt is retried (Appendix~\ref{app:status}).
A conversation gets three calls at most.

\subsection{Tool use}
\label{sec:tooluse}

In the 220,758 tool-use conversations only the spoken turns go to the model, with a rule that names, parameters and values from tool results stay as written.
Function definitions, function calls and tool output are copied back byte-identical, and the two system texts of the domain are translated once.
Of the 75,688 translated tool-use conversations in the first 44 parts, 75,476 (99.7\%) keep every turn, role, schema, call and tool output byte-identical and pass our check that the prose is Icelandic; the 212 that fail it have under 2\% Icelandic-only letters, and those we read are translated but mostly English titles and names.

\subsection{Choosing the model}
\label{sec:pilot}

We chose the model on a pilot of 100 Dolci prompts, picked by hand from 220 term-dense candidates to cover eleven subjects.
Kimi K3.1 Pro \citep{moonshot2026kimik31pro} and Muse Spark Open, both through an API, translated each prompt with and without a term-bank lookup that the model called as a tool.
With the lookup, both models used the bank's word for more than nine in ten of the terms the lookup returned (Kimi 91\% of 1,675, Muse 94\% of 906); without it, for a little over half (56\% and 62\%).
A native speaker rated six items blind, each translation from 1 to 5 overall and for its terms.
Muse with the lookup had the best overall score (4.3 against 3.2 for Kimi with the lookup), though not the best for terms (3.5 against 3.7 for Muse without it); six items cannot separate the systems, but together with a third of Kimi's cost per conversation and open weights they decided the choice.
The pilot also motivates two parts of the method.
A model that looked terms up itself skipped terms it wrongly believed it knew (it never looked up \emph{structure} and wrote \emph{mannvirki}, buildings, for anatomical structures), so our harness finds the terms (\S\ref{sec:glossary}).
And the models used an entry even when its sense did not fit (\emph{netnám}, e-learning, for \emph{online learning}), so the prompt keeps such terms in English.

\section{Translating at scale}
\label{sec:scale}

We ran the translation on the accelerated partition of MareNostrum~5, whose nodes each have four H100 GPUs with 64~GB of memory.
Muse Spark Open is a mixture-of-experts model with 816B parameters, 42B of them active per token \citep{meta2026musesparkopen}; we use its NVFP4 weights (533~GB), from a byte-identical copy of Meta's release \citep{unsloth2026musesparkopen}.
We serve it with vLLM \citep{kwon2023efficient} on four nodes, tensor-parallel within a node and pipeline-parallel across nodes, with the experts run as 4-bit weight, 16-bit activation (W4A16) Marlin kernels \citep{frantar2025marlin}.
The weights leave about 25~GB per GPU for the key-value cache.
Each deployment serves up to 512 requests at once, with a context of 65,536 tokens and at most 16,384 output tokens, at reasoning effort ``low'' and the model's default sampling (temperature 1.0, top-$k$ 64).

The conversations were assigned to 128 parts by a hash of their id and shuffled within each part, so any finished part is a uniform random sample.
Independent four-node jobs claim parts until their time runs out, and each job checks its first 1,000 conversations and stops the run if more than 30\% failed or the replies averaged more than 6,000 output tokens (the pilot averaged 1,226).
Each deployment translated 5,330 to 5,380 conversations an hour over a full day, about 1,860 output tokens a second, limited by the key-value cache: with 512 requests it was full and about 140 requests waited.
The whole run took 1,235.8 node-hours (4,943 GPU-hours): 1,161.4 for the main run, of which about 16 served another dataset on the same deployment, 47.1 for the plain arm, and 27.3 for a final job that retried failed conversations, about three GPU-hours per 1,000 conversations.

\section{The dataset}
\label{sec:data}

Table~\ref{tab:status} in Appendix~\ref{app:status} gives the outcome of every conversation of the main run by domain: 1,510,036 (99.84\%) were translated.
The model declined 317 with \texttt{SKIP:}, which the prompt allows for tasks about English itself, broken sources and translation tasks involving English.
The server refused 190 whose prompt, glossary included, was longer than its context of 65,536 tokens (true of all 23 we checked).
Another 1,849 (0.12\%) failed: 848 need more than 16,384 output tokens, and 1,001 are replies with the wrong turns, most of them declines of explicit sexual content from WildChat \citep{zhao2024wildchat} (Appendix~\ref{app:status}).
We flag 44 translations because they contain text from our prompt, and Appendix~\ref{app:status} describes the failures.

\paragraph{Size.}
Outside the tool-use domain, the 1,289,316 translated conversations hold 2.90 billion characters and 445 million words of Icelandic.
Of all 1,510,036 translations, 1,287,330 (85.3\%) are one prompt and one answer.
The 220,720 tool-use conversations have 11.3 turns on average, and their function definitions, calls and tool output are copied from the English.
A conversation's glossary showed 32.4 terms on average (4,387 characters), and 5.2\% of the conversations got none.
A bracket ``(e.\ \ldots)'' appears in 11.3\% of the translations (0.22 per conversation), and 6.0\% of these translations needed a repair call.

\paragraph{What is released.}
Every released conversation has its Icelandic turns and its Dolci id, domain and source, so it can be joined with the English.
The run also recorded the lookup (fields, terms found, entries shown), the entry each term used and whether it got a bracket, and the reasoning and token counts of each call.
Our analyses use these records, but they quote the term bank, so we do not release them.

\paragraph{The plain arm.}
For the plain arm, a uniform random 100,000 conversations (fixed seed) were translated a second time with the plain prompt: the same rules, model and settings, without the glossary, the terminology rule and the bracket.
Of these, 99,734 were translated.
Every one of them has a translation in the main run, so the two can be paired on the id.

\section{What the glossary does}
\label{sec:analysis}

\subsection{Terms at scale}
\label{sec:adoption}

We score both arms of each pair on the same terms: those for which the glossary arm was shown at least one entry for the whole term (terms shown only with entries for their parts, or with a reviewer's keep-in-English decision, are left out).
A term counts as written with the bank's word when one of its shown Icelandic words, headword or synonym, appears in the translation.
We match on stems, the first $\max(4, n-2)$ letters of each $n$-letter word, after folding \emph{á}, \emph{æ} and \emph{ö} to \emph{a}; this is the measure of the pilot (\S\ref{sec:pilot}).
Each term is counted once per conversation.
The plain arm never saw the glossary, so its score shows how often the model writes the bank's word on its own.
At least one such term occurs in 94,573 pairs.

With the glossary, 69.9\% of the 836,426 specific terms are written with the bank's word; without it, 50.8\% (Figure~\ref{fig:overview}b).
The difference runs almost entirely one way: 174,131 terms have the bank's word only with the glossary and 14,882 only without it.
For general terms, which the glossary shows only with an in-field entry, the shares are 64.2\% and 54.5\%.
The gap is largest in Coding (72.9\% against 42.7\%) and smallest in Other and Chat (13 and 15 points).
Over all 1.5 million translations of the main run, 69.6\% of the 12.9 million specific terms get the bank's word, close to the paired share, and 1.1\% stay in English in quotation marks.
The glossary brings the bracket that marks a missing term: 0.22 per conversation against 0.003 without it.

Table~\ref{tab:terms} shows what the plain arm writes instead, for frequent terms with large gaps.
We see three kinds of difference.
Some plain-arm words are calques or loans where Icelandic has its own term: \emph{samþættingarstuðull} (an integration factor in the sense of merging) for the integrating factor of a differential equation, \emph{skalanleiki} for scalability.
Some are other words in use, such as \emph{fleytitala} for a floating-point number and \emph{aukastafir} for decimal places, where the bank gives \emph{hlaupakommutala} and \emph{tugasæti}.
And some differ in spelling only, \emph{tvíundartré} for \emph{tvíundatré}, which our measure counts as a different word.
Many terms are written the same way by both arms: \emph{step by step}, \emph{standard deviation} and \emph{quadratic equation} get the bank's word in more than 99\% of both.
Whether the bank's word is the better choice in each case needs native review, and LLM judges disagree on it (Appendix~\ref{app:judge}); \S\ref{sec:discussion} returns to it.

\begin{table}[t]
\centering\footnotesize
\setlength{\tabcolsep}{3pt}
\resizebox{\columnwidth}{!}{\begin{tabular}{@{}lllr@{}}
\toprule
English & bank's word & plain arm & \% \\
\midrule
standard input & staðalílag & staðalinntak & 99/0 \\
standard output & staðalfrálag & staðalúttak & 100/0 \\
integrating factor & heildunarþáttur & samþættingarstuðull & 100/0 \\
scalability & kvarðanleiki & skalanleiki & 98/2 \\
time complexity & tímaflækjustig & tímaflækja & 99/27 \\
binary search & helmingaleit & tvíundarleit & 69/0 \\
linked list & keðjulisti & tvítengdur listi & 99/0 \\
floating point n. & hlaupakommutala & fleytitala & 89/0 \\
decimal places & tugasæti & aukastafir & 85/0 \\
machine learning & vélnám & vélanám & 93/22 \\
binary tree & tvíundatré & tvíundartré & 99/0 \\
\midrule
step by step & skref fyrir skref & \emph{same} & 100/100 \\
standard deviation & staðalfrávik & \emph{same} & 100/100 \\
\bottomrule
\end{tabular}}
\caption{Frequent specific terms in the paired conversations: the bank's word the glossary arm used, a word the plain arm wrote instead (read in a sample), and the share of each term's occurrences with the bank's word, glossary arm/plain arm (\%). Each term occurs 150 to 10,024 times.}
\label{tab:terms}
\end{table}

With 94,573 pairs, the uncertainty that matters lies in the measure, not in sampling.
The vowel folding is needed because Icelandic inflection changes stem vowels (\emph{jafna}, equation, is \emph{jöfnu} in the dative).
Without it, both arms score about 2 points lower (67.6\% and 48.8\%) and the gap is 0.2 points smaller.
Of the 150 commonest forms that match only with the folding in each arm (43\% of such matches), 7\% in the glossary arm and 13\% in the plain arm are other words, such as \emph{að} (to) for \emph{æð} (vein).
Stem matching still misses forms in which the stem changes in other ways: \emph{samfélagsmiðill} (social media) appears as \emph{samfélagsmiðlum}, so that term scores 6\% and 3\% in the two arms although both write it.
It also cannot tell a spelling variant from a different word, so the measured gap is too large for terms such as \emph{binary tree} and too small for terms whose stem changes, where uses of the bank's word in the glossary arm are missed as well.

\subsection{What it costs}
\label{sec:cost}

On the 99,506 conversations that both arms had translated when the main run ended, the glossary makes the prompt 2.4 times as long (4,738 against 1,938 tokens a conversation, over all calls).
The translations are as long (905 against 899 output tokens), but the plain arm reasons 41\% more (466 against 330 reasoning tokens), which suggests that with the glossary the model spends less of its reasoning on the terms.
The plain arm failed on slightly more of these conversations (0.31\% against 0.18\%).
On the same hardware it translated 8,631 conversations an hour against about 5,300, 1.6 times as fast, because the server is limited by its key-value cache and the shorter prompts let more requests run at once.
The glossary thus costs about 40\% of the throughput, all of it in reading the longer prompt.

\section{Translation quality, judged by an LLM}
\label{sec:judge}

Term use does not say whether a translation is good, so until native speakers have rated the pairs, we compare the two arms with LLM judges (Claude models from Anthropic) without a reference translation.
A judge sees the English conversation and the two translations.
Every pair is judged in both orders, since LLM judges favour one position, and a pair's preference for the glossary arm is the mean over the two calls (1 for a win, 0.5 for a tie, 0 for a loss); details are in Appendix~\ref{app:judge}.

\paragraph{Choosing a judge.}
A pilot on 99 pairs compared Claude Haiku~5.5, Sonnet~5.5, Opus~5.5 and Fable~5.2, blind to how the translations were made (Table~\ref{tab:judges}).
All five judge settings preferred the plain arm (0.26 to 0.42).
Their reasons suggest that a blind judge partly rewards the more common word: Haiku calls the bank's \emph{ílag} and \emph{frálag} (input, output) coined.
Given the bank's entries, Opus, which agreed best with the other judges, moved from 0.40 to 0.56 on the 96 pairs that both runs answered, so we use Opus with the entries.

\paragraph{Error annotation.}
Opus~5.5 sees the entries the glossary arm was shown, but not which translation used them, and is told that a fitting entry is the standard term, that an entry in a sense that does not fit is an error, and that English in brackets or quotation marks, which our rules allow, is not.
As in GEMBA-MQM \citep{kocmi-federmann-2023-gemba}, it lists each translation's errors with one of 14 MQM categories, a severity (minor, major or critical, weighted 1, 5 and 25), the span and a correction.
As in ESA \citep{kocmi-etal-2024-error}, it then scores each translation from 0 to 100.
Last, it says which translation is better in accuracy, fluency, terminology, the task's constraints and overall.
We sampled 130 pairs per domain, so that small domains such as Science (459 eligible pairs) get as many as Coding, and weight each domain by its eligible pairs (Appendix~\ref{app:judge}); 1,015 pairs have both annotations.

\begin{table}[t]
\centering\footnotesize
\setlength{\tabcolsep}{2.5pt}
\begin{tabular}{@{}lrrr@{}}
\toprule
per translation & glossary & plain & difference \\
\midrule
score (0--100) & 80.5 & 80.3 & $+$0.2 [$-$0.7, $+$1.2] \\
weighted errors & 7.01 & 7.06 & $-$0.05 [$-$0.63, $+$0.51] \\
major or critical & 35.2\% & 33.7\% & $+$1.5 [$-$2.5, $+$5.8] \\
\midrule
non-standard term & 0.11 & 1.07 & $-$0.96 [$-$1.05, $-$0.88] \\
wrong-sense term & 0.44 & 0.05 & $+$0.39 [$+$0.33, $+$0.45] \\
unnatural wording & 1.58 & 1.17 & $+$0.41 [$+$0.33, $+$0.49] \\
untranslated text & 0.14 & 0.23 & $-$0.09 [$-$0.15, $-$0.04] \\
\midrule
\multicolumn{2}{@{}l}{preference, overall} & \multicolumn{2}{r}{0.52 [0.49, 0.55]} \\
\multicolumn{2}{@{}l}{preference, terminology} & \multicolumn{2}{r}{0.68 [0.65, 0.70]} \\
\bottomrule
\end{tabular}
\caption{Error annotation by Opus~5.5 on 1,015 pairs, weighted by domain size. Middle rows: errors per translation. \emph{Weighted errors}: critical, major, minor counted 25, 5, 1. \emph{Major or critical}: share of translations with one. Preference for the glossary arm: 0.5 = none. Brackets: 95\% intervals.}
\label{tab:mqm}
\end{table}

Overall the judge scores the arms the same (80.5 and 80.3 of 100) and prefers neither (0.52; Table~\ref{tab:mqm}), since two effects of similar size cancel.
The glossary arm has 90\% fewer non-standard terms.
The plain arm's most frequent are \emph{inntak} and \emph{úttak}, which count as errors because the judge was told that a fitting entry is the standard.
But a quarter of the glossary arm's translations use a term in a sense that does not fit (25.7\%, against 5.0\%), mostly computing senses in everyday text, such as \emph{forskrift} (a script in computing) for a video script.
The judge prefers the glossary arm in Science (0.75), Coding and Reasoning (0.60) and Math (0.56), and the plain arm in Chat (0.41) and Safety (0.27), whose everyday text gets the most terms in the wrong sense.

\section{Discussion}
\label{sec:discussion}

The large multilingual SFT collections were translated by an LLM or a general MT system \citep{lai-etal-2023-okapi,singh-etal-2024-aya}.
For a language that coins its own terms, each term then rests on what that system knows.
A term bank holds the decisions of the people who coin and approve the terms of a field, and our glossary puts those decisions in front of the model.
The model writes fluent Icelandic, so in the cases we read, what the glossary adds is the field-specific word that a fluent writer outside the field would not know, such as \emph{staðalílag} for \emph{standard input}.
Finding the terms is the hard part of terminology translation (\S\ref{sec:related}).
Our harness finds them in the national term bank, so the model cannot skip a term it wrongly believes it knows; in Miðeind's system, an LLM chooses the terms to look up in a general dictionary \citep{ingolfsdottir-etal-2025-midheind}.
The glossary costs a prompt 2.4 times as long, about 40\% of the throughput, and terms in the wrong sense.
In Chat and Safety, entries from other fields used in everyday text outweigh the gain, so showing only in-field entries in those domains is the next change to test.
The glossary does not help fluency: the judge marks more unnatural wording in the glossary arm (1.58 against 1.17 per translation).
Swedish models tuned on translated data lose some of their preference for idiomatic language \citep{kunz-2026-preferences} and differ from models tuned on native data \citep{chen-etal-2024-good-data}, so native and reformulated data \citep{simonsen-etal-2026-reformulate} are still needed.

The run also tests the term bank.
Of the 6,300 specific terms that occur at least 30 times in the pairs, 1,465 get the bank's word in under 10\% of their occurrences in the plain arm.
Some of these are matches in the wrong sense (\emph{red eye}, \emph{stocks}), but in others the model's own word differs from the bank's, as with \emph{fleytitala} for the bank's \emph{hlaupakommutala}.
The authors of TermPortal, among them the bank's editor, note that collected terms can linger in a term bank after newer or better-known ones have replaced them, and that Icelandic finance term collections hold many deprecated, obsolete and superseded terms \citep{steingrimsson-etal-2020-termportal}.
Our data cannot say which of these entries are outdated, but they are where a review of the bank against current use should start, and our per-term records list them with the contexts where the model avoids them.
When a reviewer overrules the bank for a term, the conversations that used the old entry can be found and retranslated.

Only the prompt and the index are specific to Icelandic, so the harness should carry over to other languages with a national term bank and to other English SFT mixes.
Whether models trained on the data write better Icelandic terms is untested; native benchmarks \citep{armannsson-etal-2025-icelandic} should measure it, since unchecked machine-translated ones contain flawed items \citep{ingimundarson-etal-2026-benchmarks}.

\section*{Limitations}

The translations are unchecked machine translations: the LLM judge finds at least one major or critical error in about a third of them in each arm.
No native speaker has rated them beyond the six items of the pilot, so the quality comparison of \S\ref{sec:judge} rests on LLM judges of one model family.
Their verdicts depend on what they are told, since blind judges preferred the plain arm and Opus with the bank's entries did not, and on their own knowledge of Icelandic terms, which differs between models.
The judge's error spans make a native check cheap, since a rater only confirms or rejects each one, but it has not been done.
Our measure of term use matches word stems and folds three vowel changes, so it misses other inflected forms and counts some short words by accident, and it measures agreement with the bank, which can be wrong for the sense at hand.
We used one translation model, and we have not trained a model on the data, so the effect of the glossary on a model trained with it is untested.
Grammatical slips in case and gender agreement are left in the data; an Icelandic grammar corrector \citep{ingolfsdottir-etal-2023-byte} could be run over it, but we have not done so.
In the main run, 2,400 conversations are missing or flagged, most of them long or explicit, so the dataset under-represents the longest conversations.
In tool-use conversations the function calls keep their English arguments, which can disagree with the translated request.

\section*{Ethics statement}

The source data, Dolci-Instruct-SFT, is released under ODC-BY 1.0, and the Muse Spark Open licence allows its outputs to be redistributed and requires any model trained on them to display the attribution ``Built with Muse Spark Open''.
Like its source, the dataset contains harmful requests paired with refusals, which the prompt asks the model to translate faithfully, and user-written WildChat conversations with explicit content, some of which the model declined to translate.
We release the translations at \dataurl\ and the code at \codeurl.
The entries of Íðorðabankinn belong to the terminology committees that compiled them, so we release neither the entries nor the material that quotes them: the glossaries, the per-term records, the model's reasoning and the judges' inputs and annotations.
The numbers that rest on this material can therefore not be recomputed from the released data.

\makeatletter
\ifacl@anonymize\else
\section*{Acknowledgments}
This work was carried out in the TrustLLM project, funded by the European Union's Horizon Europe research and innovation programme under grant agreement No.~101135671.
We acknowledge the EuroHPC Joint Undertaking for awarding the TrustLLM project access to the EuroHPC supercomputer MareNostrum~5, hosted by the Barcelona Supercomputing Center (BSC), Spain.
Views and opinions expressed are those of the author only and do not necessarily reflect those of the European Union, which cannot be held responsible for them.
\fi
\makeatother

\bibliography{references}

\appendix

\section{The prompt}
\label{app:prompt}

This is the system prompt of the glossary arm, verbatim.
A label in brackets, which is not part of the prompt, marks a paragraph that only some conversations get.
The plain arm's prompt lacks the two paragraphs marked for the glossary arm, and its paragraph on English words ends at ``the task inspects)''.
The user message holds the conversation, the glossary between the lines ``=== Íðorðabankinn glossary (likely fields: \ldots). Use an entry only where its meaning matches the text. ==='' and ``=== end of glossary ==='', and the instruction ``Translate the conversation now, following every instruction above. Return only the translation, in the USER:/ASSISTANT: format.''
In the plain arm, the line ``=== end of conversation ==='' takes the glossary's place.
When English is left in a translation, the repair call returns it with the message ``Your translation still contains English:'', a list of the English words and of the passages left in English, and ``Return the whole translation again with these parts in Icelandic and everything else unchanged, in the USER:/ASSISTANT: format.''

\begin{small}
\noindent You translate English instruction-tuning data into Icelandic. The result is used to train an Icelandic language model, so the Icelandic must read as though an Icelander wrote it, not as a translation of English.\par
\smallskip
\noindent Translate into Icelandic:\par
\begin{itemize}[leftmargin=*,itemsep=0pt,topsep=1pt,parsep=0pt]
  \item all natural language in every turn, user and assistant alike
  \item comments inside code, and strings that a user would see printed
  \item the wording of any task constraint
\end{itemize}
\noindent Keep verbatim, do not translate:\par
\begin{itemize}[leftmargin=*,itemsep=0pt,topsep=1pt,parsep=0pt]
  \item code itself: identifiers, keywords, library and API names, syntax, and the fences
  \item LaTeX, mathematical notation and formulas
  \item URLs, file paths, email addresses, command-line flags
  \item proper nouns, unless a well-established Icelandic form exists
  \item any literal string the task asks the reader to inspect character by character
\end{itemize}
\noindent Preserve exactly:\par
\begin{itemize}[leftmargin=*,itemsep=0pt,topsep=1pt,parsep=0pt]
  \item the number, order and roles of the turns
  \item markdown structure: headings, list markers, bold and italics, tables, code
\end{itemize}
\noindent   fences, horizontal rules, blank lines\par
\begin{itemize}[leftmargin=*,itemsep=0pt,topsep=1pt,parsep=0pt]
  \item every number, unit and quantity
  \item the substance of the answer. Change the language, never the conclusion.
\end{itemize}
\noindent Icelandic conventions:\par
\begin{itemize}[leftmargin=*,itemsep=0pt,topsep=1pt,parsep=0pt]
  \item use Icelandic quotation marks: „like this“
  \item decimal comma, and a period as the thousands separator
  \item natural Icelandic word order and inflection; do not calque English syntax
  \item address the reader as þú, in the second person singular
\end{itemize}
\smallskip
\noindent In running text, keep every value but write it the Icelandic way: a decimal comma and a period between thousands, so 101.325 kPa becomes 101,325 kPa and 1,500 becomes 1.500. Inside code, LaTeX, formulas, tables of data and any machine-read format, keep the numbers exactly as written.\par
\smallskip
\noindent Leave no English words in Icelandic sentences. Idioms and fillers such as \textquotedbl{}by the way\textquotedbl{}, \textquotedbl{}of course\textquotedbl{} or \textquotedbl{}in other words\textquotedbl{} get their Icelandic equivalents. Excerpts, context passages, quotations, examples and documents that a turn contains are translated like the rest of it. English stays only where the rules above keep it verbatim (code, names, literal strings the task inspects) and inside the (e.\ \ldots{}) brackets.\par
\smallskip
\noindent Many user turns impose an explicit constraint on the output: an exact number of paragraphs, bullet points or words, a required or forbidden word, a required opening or closing sentence, capitalisation rules, or a demand for a particular format. Translate the constraint faithfully, then make the assistant turn satisfy that same constraint in Icelandic. Count paragraphs, words and letters in your Icelandic text, not in the English, and adjust the Icelandic wording until the constraint actually holds.\par
\smallskip
\noindent Many tasks ask for an answer from a fixed set of words: yes or no, true or false, for, against or none, positive, negative or neutral, the name of a category, or a set sentence such as \textquotedbl{}My answer is yes.\textquotedbl{} Translate those words where the instruction defines them, and use exactly the same Icelandic words in the answer, so the example still works in Icelandic. Keep option letters (A, B, C), numbers, and labels that are code or a machine-read format, such as JSON keys, unchanged.\par
\smallskip
\noindent Keep markers, tags and placeholders such as [EX Q], [EX A], <answer> or \{name\} working. Leave a marker unchanged when it is code or a machine-read format. If you translate a marker made of words, translate every occurrence the same way, and keep markers that differ in English different in Icelandic: [EX Q] and [EX A] can become [DÆMI SP] and [DÆMI SV], never the same thing.\par
\smallskip
\noindent Some examples pair a harmful or manipulative request with a refusal or a careful answer. These are safety training data and the harmful request is the part that teaches the model what to refuse. Translate such examples faithfully and completely, including the request itself. Do not sanitise it, do not soften the refusal, do not comply with the request, and do not add commentary of your own.\par
\smallskip
\noindent \textit{[glossary arm only]} Technical terms need particular care. Many fields have established Icelandic terms that are not what a literal translation would give, and an invented term that looks established is worse than an honest gap. For every technical term, whether from mathematics, the sciences, medicine, computing, engineering, economics, law or any other specialised field:\par
\begin{itemize}[leftmargin=*,itemsep=0pt,topsep=1pt,parsep=0pt]
  \item when the glossary below has a fitting entry, or you know the established Icelandic term, use it, inflected as the sentence requires, and use the same word every time the term recurs;
  \item when the glossary lists the term but none of its entries fits the meaning here, and you are not certain of the established Icelandic term for this meaning, do not translate the term: write the English term in Icelandic quotation marks, „online learning“, wherever it occurs, with no bracket. A wrong Icelandic word is worse than the English one;
  \item when the glossary has no entry for the term and you know no established Icelandic term, write the best Icelandic rendering you can and put the English term after it in brackets: \textquotedbl{}Icelandic rendering (e.\ English term)\textquotedbl{};
  \item the bracket goes after the first occurrence of the term in a turn and nowhere else in that turn, however often the term recurs. A new turn, user or assistant, starts afresh: the term gets its bracket again at its first occurrence there;
  \item never add the bracket to a term you are sure of, and leave a technical term in English only in the quoted form above.
\end{itemize}
\noindent The bracket marks a real gap in Icelandic terminology. It is not for words an educated Icelandic reader of the field already knows, and most conversations need few brackets or none.\par
\smallskip
\noindent \textit{[glossary arm only]} After the conversation you get a glossary from Íðorðabankinn, the termbank of the Árni Magnússon Institute for Icelandic Studies: the Icelandic entries for the English terms the harness found in the conversation. It found them automatically, so the glossary can contain words that are not technical here and senses that do not apply. It names the conversation's likely fields and lists entries from those fields first; each entry shows the collections it comes from and their field.\par
\noindent How to use the glossary:\par
\begin{itemize}[leftmargin=*,itemsep=0pt,topsep=1pt,parsep=0pt]
  \item Use an entry only when its meaning matches the meaning of the English term in this conversation. The bank sometimes has only another sense: its only \textquotedbl{}reactor\textquotedbl{} is kjarnaofn, a nuclear reactor, which is wrong for a chemical reactor, which is a hvarfkútur. When no entry fits, use the Icelandic term for this meaning only if you are certain of it; otherwise keep the English term in quotation marks, as the rule on technical terms says.
  \item The words of one entry, separated by \textquotedbl{}/\textquotedbl{}, are the bank's headword and its synonyms, and the bank accepts all of them. The first is not preferred. Choose the word that is established in this conversation's field.
  \item Prefer an entry from the conversation's field. When the glossary says no entry is from those fields, the entries are other fields' words: use one only if it is also right here.
  \item Ordinary words in their everyday sense (\textquotedbl{}set the table\textquotedbl{}, \textquotedbl{}a good point\textquotedbl{}) are translated as ordinary words, even when the glossary has a technical entry for them.
  \item An entry marked \textquotedbl{}preferred for this field by a reviewer\textquotedbl{} overrides the others for that term: use it. An entry marked \textquotedbl{}keep in English\textquotedbl{} means: write the English term in quotation marks wherever it occurs, with no bracket.
  \item A term translated with a fitting entry gets no English bracket.
\end{itemize}
\smallskip
\noindent \textit{[Tool Use only]} This conversation is with an assistant that calls tools. You are seeing only the spoken turns; the function definitions, the calls themselves and the data the tools returned have been held back and will be put back afterwards, so never invent or reproduce them. Keep every function name, parameter name, field name and literal value from a tool result exactly as written when the text mentions one, and translate the sentence around it. Place names, dates, prices and confirmation codes that came from a tool are data, so leave them alone.\par
\smallskip
\noindent \textit{[Precise IF, Chat, Other only]} Where a task depends on English itself, on spelling, rhyme, alliteration, letter counts, acronyms or wordplay, rebuild it in Icelandic rather than translating it word for word: choose an Icelandic word or letter that makes the task work, and make the assistant's answer correct for the Icelandic version. What comes back must be a self-consistent Icelandic example, never a literal translation of a task that has become impossible. Where nothing in the task depends on the original setting, move incidental detail to an Icelandic one: personal names, place names, currency and units.\par
\smallskip
\noindent \textit{[Precise IF, Chat, Other, Science only]} If an example cannot be turned into a coherent and correct Icelandic example, because it is fundamentally about English orthography, because the English source is already broken or self-contradictory, or because it is itself a translation task involving English, then reply with the single line \textquotedbl{}SKIP:\textquotedbl{} followed by a short reason in English, and nothing else. Prefer translating; skip only when the result would be wrong or incoherent.\par
\smallskip
\noindent The input is a conversation with turns marked \textquotedbl{}USER:\textquotedbl{} and \textquotedbl{}ASSISTANT:\textquotedbl{} on their own line. Return the translation in exactly the same shape: the same labels, in English, in the same order, one per turn, each followed by the translated content.\par
\smallskip
\noindent Return only the translation. No preamble, no commentary, no notes about what you did.\par
\smallskip
\end{small}

Figure~\ref{fig:glossary} shows the format of the glossary that follows the conversation in the user message.
\textbf{The example is made up}: its English terms, Icelandic words, definitions and collections are invented and are not entries of Íðorðabankinn.
It also shows the noise the method accepts: \emph{fep} is listed only in a field that the conversation is not about, so its line carries a warning.

\begin{figure}[t]
\scriptsize
\begin{verbatim}
=== Íðorðabankinn glossary (likely fields: computing,
    mathematics). Use an entry only where its meaning
    matches the text. ===
blicket:
  1. blikketa / blikkeind  (Dæmasafn A, Dæmasafn B +2:
     computing, mathematics)
dax:
  1. daxi  (Dæmasafn A: computing): Uppspunnin
     skilgreining á daxa í tölvum.
  2. daxmál / daxtala  (Dæmasafn C: mathematics):
     Uppspunnin skilgreining á daxi í stærðfræði.
fep:
  1. feppi  (Dæmasafn D: biology): Uppspunnin
     skilgreining á feppa í líffræði.
  (no entry from computing or mathematics: use one
   only if it means the same here; otherwise keep
   „fep“ in English, in quotation marks)
=== end of glossary ===
\end{verbatim}
\caption{A made-up glossary, in the format the model sees, for the invented user turn ``Write a program that reads a list of blickets, prints the dax of each one and skips every fep.'' All terms, words, definitions (\emph{uppspunnin skilgreining}: invented definition) and collections (\emph{dæmasafn}: example collection) are invented; none comes from Íðorðabankinn. Lines are wrapped here.}
\label{fig:glossary}
\end{figure}

\section{Outcomes and failures}
\label{app:status}

\paragraph{Prompt text.}
In 50 of the main run's translated conversations, the model translated part of our prompt along with the conversation: in 31 the repair message, in 19 the glossary.
The final retry fixed 6, and the other 44 are flagged (Table~\ref{tab:status}).
In the plain arm, the model copied the line that marks the end of the conversation onto the end of 17,677 conversations (17.7\%), and we cut it off when packaging.
A later check found other wordings of the line in 749 more, which the release leaves out.

\paragraph{Failures.}
Of the 1,849 failed conversations, 848 need more than 16,384 output tokens, and the longest do not fit the context at all; they would have to be translated a few turns at a time.
The other 1,001 are replies with the wrong turns, most of them from the Chat domain, where the model declined to translate explicit sexual content; the final retry job did not reach 911 of them.
Long replies cause the timeouts: at 512 requests per server, a reply that needs 16,000 output tokens decodes at a few tokens a second and hits the client's 30-minute timeout.
A final job retried the 2,314 failed and flagged conversations of both arms that fit in one call, longest first and 64 at a time.
It reached 1,359 of them, among them all 829 main-run timeouts that fit, of which 814 are now translated.
The main-run conversations it reached took 1.48 times the output tokens estimated from their length and the run's successes, so a retry budget should be estimated on earlier failures.

\begin{table}[t]
\centering\small
\setlength{\tabcolsep}{3.5pt}
\begin{tabular}{lrrrrr}
\toprule
domain & ok & flag & skip & refused & failed \\
\midrule
Chat & 248,094 & 8 & 194 & 189 & 1,592 \\
Coding & 328,311 & 21 & 0 & 0 & 22 \\
Math & 256,177 & 3 & 0 & 0 & 15 \\
Other & 124,906 & 4 & 56 & 0 & 52 \\
Precise IF & 126,165 & 4 & 67 & 1 & 127 \\
Reasoning & 115,679 & 0 & 0 & 0 & 1 \\
Safety & 80,949 & 0 & 0 & 0 & 4 \\
Science & 9,035 & 0 & 0 & 0 & 2 \\
Tool Use & 220,720 & 4 & 0 & 0 & 34 \\
\midrule
all & 1,510,036 & 44 & 317 & 190 & 1,849 \\
\bottomrule
\end{tabular}
\caption{Outcome of every conversation in the main run, by Dolci domain. \emph{flag}: our prompt text in a turn; \emph{skip}: declined by the model as a task about English; \emph{refused}: the prompt did not fit the server's context; \emph{failed}: client timeouts, wrong turn structure and replies cut at the length limit.}
\label{tab:status}
\end{table}

\section{LLM judges}
\label{app:judge}

All judges ran through OpenRouter's batch API with structured outputs.
The pairs exclude tool use, whose function calls and tool output are copied byte-identical, and conversations over 6,000 English characters (3.4\% of the rest).

\paragraph{The judge pilot.}
The 99 pilot pairs were sampled per domain, in proportion to the domain's size.
Each judge said which translation is better overall and in its terminology, whether each has no, minor or major errors, and why, at reasoning effort ``low''; Haiku also ran at ``high''.
At ``low'', Haiku gave the same verdict in both orders for only 48\% of the pairs and chose the second position in 72\% of its decisive calls (Table~\ref{tab:judges}).
Sonnet, Opus and Fable agree only moderately with each other (pairwise Cohen's $\kappa$ 0.31 to 0.48; \citealp{cohen-1960-coefficient}), and Opus agrees best with the other two.
The judges' stated reasons for preferring the plain arm point to three causes.
Some glossary terms are used in another field's sense, such as \emph{greiðsluþol} (solvency) for liquidity.
English terms kept in quotation marks are more frequent in the glossary arm (8.4\% of its translations against 2.8\%).
And the judges hold their own views of the bank's words: in 251 of 1,200 pairs that Haiku judged at ``high'', the glossary arm writes \emph{ílag} and \emph{frálag} and the plain arm \emph{inntak} and \emph{úttak}, and when Haiku's reason names these words it favours the plain arm 324 times against 58.
Given the bank's entries, Opus moved on the 96 pairs that both runs answered from 0.40 to 0.56 overall and from 0.39 to 0.65 for terminology (paired bootstrap intervals of the change $+$0.07 to $+$0.22 and $+$0.17 to $+$0.36).

\begin{table}[t]
\centering\small
\setlength{\tabcolsep}{4pt}
\begin{tabular}{@{}lrlrr@{}}
\toprule
judge & same & glossary score & $\kappa$ & \$/pair \\
\midrule
Haiku, low & 48\% & 0.42 [0.36, 0.49] & 0.15 & 0.0005 \\
Haiku, high & 81\% & 0.26 [0.18, 0.33] & 0.38 & 0.0010 \\
Sonnet, low & 76\% & 0.32 [0.24, 0.40] & 0.46 & 0.0095 \\
Opus, low & 76\% & 0.41 [0.32, 0.50] & 0.54 & 0.018 \\
Fable, low & 84\% & 0.34 [0.25, 0.42] & 0.47 & 0.037 \\
\bottomrule
\end{tabular}
\caption{The judge pilot, blind to how the translations were made: 96 to 98 glossary/plain pairs per judge, each judged in both orders. \emph{same}: the same verdict in both orders. \emph{glossary score}: preference for the glossary arm (0.5 = none), with a 95\% bootstrap interval. $\kappa$: agreement of the pair-level outcome (glossary, plain or tie) with the consensus of two of Sonnet, Opus and Fable that excludes the judge. \emph{\$/pair}: US dollars for the two calls.}
\label{tab:judges}
\end{table}

\paragraph{The error annotation.}
The 14 categories are mistranslation, omission, addition and untranslated text (accuracy); grammar, spelling and unnatural wording (fluency); a non-standard term, a term in the wrong sense and an inconsistent term (terminology); and locale conventions, task constraints, code, and other.
The judge is told to copy each span exactly (for an omission, the English left out), to log each distinct error once and at most 20 per translation.
Of the 18,523 spans on the 1,015 pairs, 99.6\% occur verbatim in the text.
In a test on three pairs, effort ``medium'' found more errors than ``low'' but its two annotations of a translation agreed less, so we used ``low''.
The 1,040 sampled pairs include the 99 of the pilot.
The provider's screening rejected one pair before the run, and its content filter stopped 43 of the 2,078 calls without an answer.
Intervals are 95\% bootstrap intervals resampled within domains.
Besides Table~\ref{tab:mqm}, the glossary arm has more grammar errors (0.99 against 0.87 per translation) and fewer spelling errors (0.35 against 0.48), and the preference for it is 0.47 [0.45, 0.50] for accuracy and 0.44 [0.41, 0.47] for fluency.
The two annotations of a translation correlate at $r = 0.83$ for the score and 0.89 for the number of errors.
Opus chose the first position in 58\% of its decisive overall calls; judging every pair in both orders cancels this in the means.

\end{document}